\documentclass{article}
\usepackage{iclr2027_conference,times}
\usepackage{amsmath,amsfonts,bm}

\def\eqref#1{equation~\ref{#1}}
\def\1{\bm{1}}

\DeclareMathAlphabet{\mathsfit}{\encodingdefault}{\sfdefault}{m}{sl}
\SetMathAlphabet{\mathsfit}{bold}{\encodingdefault}{\sfdefault}{bx}{n}

\usepackage{hyperref}
\usepackage{url}
\hypersetup{hidelinks}
\usepackage{graphicx}
\usepackage{booktabs}
\usepackage{amsmath,amssymb}
\usepackage{array}
\usepackage{float}
\usepackage{placeins}
\usepackage{xcolor}
\usepackage{microtype}
\graphicspath{{figures/}}
\newif\ifcompactlayout
\compactlayouttrue
\ifcompactlayout
    \usepackage{caption}
    \makeatletter
    \renewcommand{\section}{\@startsection{section}{1}{\z@}{-4pt plus -1pt minus -1pt}{2pt plus 1pt}{\large\sc\raggedright}}
    \renewcommand{\subsection}{\@startsection{subsection}{2}{\z@}{-3pt plus -1pt minus -1pt}{1.5pt plus 1pt}{\normalsize\sc\raggedright}}
    \renewcommand{\paragraph}{\@startsection{paragraph}{4}{\z@}{2pt plus 1pt minus 1pt}{-1em}{\normalsize\bf}}
    \makeatother
\fi
\newcommand{\papertablerows}[1]{%
    \ifcompactlayout
        \renewcommand{\arraystretch}{0.82}%
        \setlength{\aboverulesep}{0.7pt}%
        \setlength{\belowrulesep}{0.8pt}%
    \else
        \renewcommand{\arraystretch}{#1}%
    \fi
}
\title{Dianjin-DocBench: A Full-Spectrum Benchmark for Financial Document OCR}

\author{%
\makebox[\textwidth][c]{%
\begin{tabular}{c}
Wen Bo$^{1,2}$,
Qian Chen$^{1}$,
Yimin Tian$^{1}$,
Xianyin Zhang$^{1}$,
Guoqing Wang$^{2}$,
Lifan Guo$^{1}$,
and Chi Zhang$^{1}$ \\[0.8em]
$^{1}$Qwen DianJin Team, Alibaba Cloud Computing \qquad
$^{2}$University of Electronic Science and Technology of China
\end{tabular}%
}%
}

\iclrfinalcopy
\begin{document}
\maketitle
% Remove the ICLR final-mode running header and its rule.
\fancyhead{}
\renewcommand{\headrulewidth}{0pt}

\begin{abstract}

Financial document parsing must preserve both the content of individual pages and the continuity of information fragmented by layout and pagination. We introduce Dianjin-DocBench, a benchmark covering 712 documents and 1,033 pages across 16 financial and finance-related categories in Chinese and English. Its manual annotation workflow separates layout analysis, content recognition, and truncated-content linking, producing page-level ground truth with unmerged regions and document-level ground truth with explicit relations and correctly consolidated text and tables. The evaluation protocol covers text, formula, table, and image parsing, alongside separate same-page and cross-page continuation tasks. We propose a new image evaluation metric that measures overlap between unions of predicted and annotated regions, accommodating differences in region granularity while penalizing both missed visual content and excess predicted area. We evaluate pipeline-based specialized VLMs, end-to-end specialized VLMs, and general VLMs under this unified protocol. By separating recognition, visual preservation, and continuation, Dianjin-DocBench provides a focused evaluation of the information retained in parsed financial documents. We will publicly release the evaluation code and benchmark dataset.
\end{abstract}

\section{Introduction}

Financial documents are the primary record through which institutions communicate economic facts and preserve the evidence used for analysis and decision-making. Most are distributed as visually structured PDFs designed for human reading, leaving their content difficult to search, aggregate, or analyze automatically. Optical character recognition (OCR) provides the bridge from these page images to machine-readable content~\citep{smith2007overview}, while modern document parsing further recovers layout and structure in representations such as Markdown or HTML~\citep{blecher2024nougat,wei2024general,poznanski2025olmocr}. These representations support financial search, retrieval-augmented generation~\citep{lewis2020retrieval}, question answering, and automated analysis. Because financial information is conveyed through both content and structure, a useful OCR output must preserve not only the recognized characters but also the structural relationships needed to interpret them.

Existing benchmarks assess this capability at different levels. Many concentrate on a single task, such as layout detection~\citep{zhong2019publaynet,pfitzmann2022doclaynet} or table recognition~\citep{zhong2020image}. More recent benchmarks evaluate several elements jointly, including text, formulas, tables, reading order~\citep{ouyang2025omnidocbench}, and multi-page structure~\citep{li2025readoc,zhou2026mpdocbench}. These benchmarks have established useful protocols for general-domain document parsing, but their data and evaluation objectives do not fully characterize financial documents.

Financial documents follow a markedly different content distribution. Complex numerical tables encode relationships that cannot be recovered from plain text alone, and seals frequently overlap printed content. Visual regions are also integral to financial documents: charts, images, and seals convey information that text transcription alone cannot fully preserve. A parser that transcribes the text while omitting or poorly localizing these regions produces an incomplete representation. Although some benchmarks evaluate images, common box-matching or coverage-based measures can be sensitive to whether the same visual content is annotated as one region or several, and may not jointly reflect missed content and excessive prediction area. Consequently, their scores do not always describe visual preservation faithfully.

Truncated content introduces a second difficulty. Financial documents frequently continue sentences, clauses, and tables across page boundaries, so the final Markdown must reconstruct content that is fragmented in the page images~\citep{qian2026lingdtvlocrstructureawaredocumentlevelparsing}. Evaluating financial document parsing therefore requires assessing not only the recognition of individual fragments, but also the reconstruction of continuous text and complete tables.

\begin{figure}[!t]
    \centering
    \includegraphics[width=1.0\linewidth]{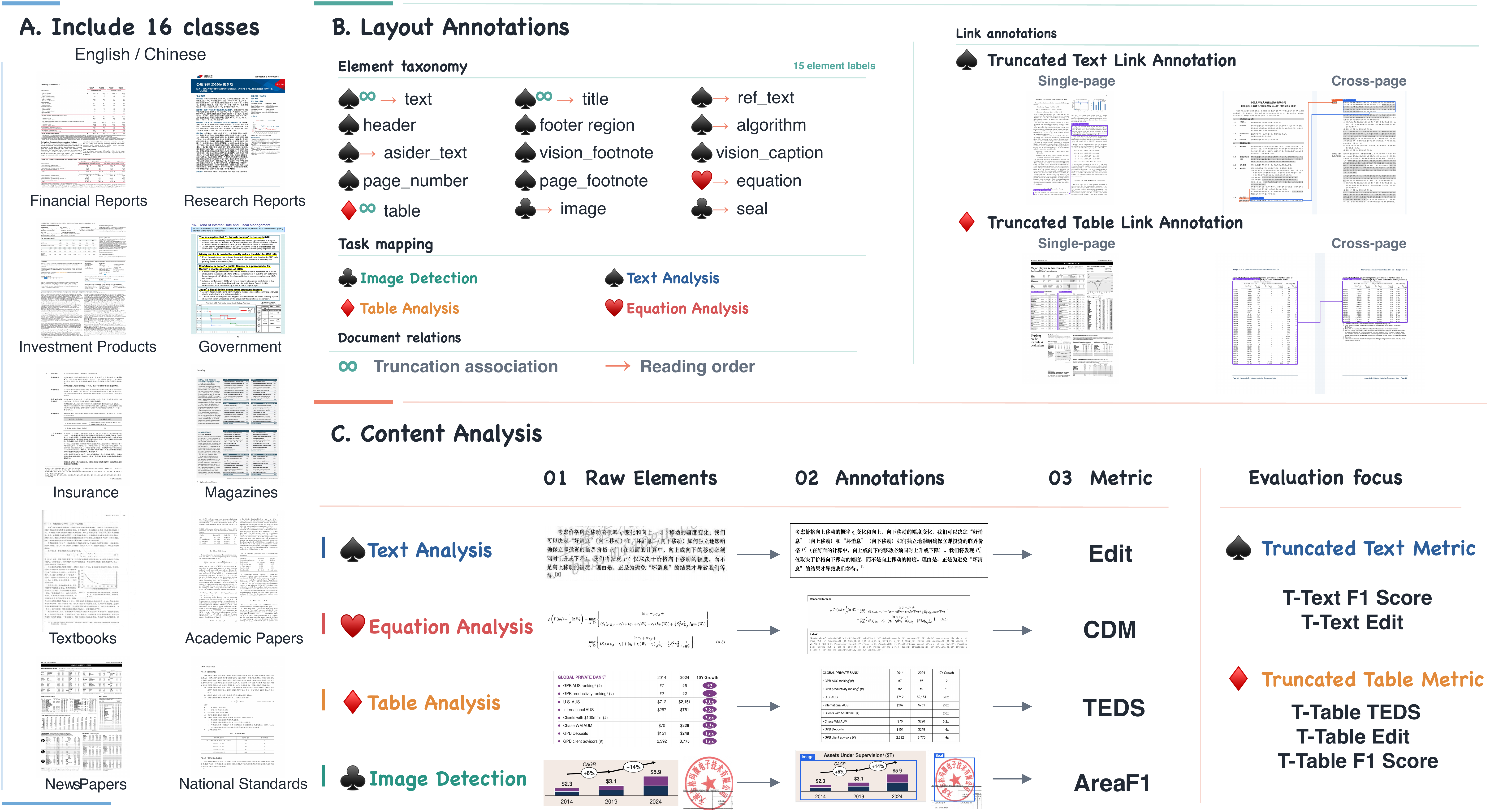}
    \caption{Overview of Dianjin-DocBench. The benchmark covers 16 financial document categories and defines 15 bounding-box classes, which are mapped to four principal page-level scoring tasks: image, text, table, and equation. Reading order and explicit same-page and cross-page links further support document-level evaluation of truncated text and tables.}
    \label{fig:overview}
\end{figure}

We introduce \textbf{Dianjin-DocBench}, shown in Figure~\ref{fig:overview}, a full-spectrum benchmark designed for financial document OCR. It contains 712 documents and 1,033 pages from 16 financial and finance-related categories in Chinese and English. Dianjin-DocBench provides detailed page annotations together with page- and document-level Markdown, reading order, visual regions, and precise relations for truncated text and tables. Its protocol evaluates local recognition and final-document reconstruction in a unified setting, with granularity-tolerant visual evaluation and document-level measurement of truncated-content reconstruction.

The benchmark makes three contributions:
\begin{itemize}
    \item \textbf{A broad financial document benchmark.} Dianjin-DocBench provides substantial bilingual coverage across 16 financial and finance-related document types, with detailed layout and content annotations as well as precise truncated-text and truncated-table relations. It supports evaluation at both page and document levels.
    \item \textbf{Granularity-tolerant evaluation of financial visual evidence.} We introduce an image evaluation method that measures recovered visual area while accommodating many-to-many region decompositions. The benchmark also reports document-level reconstruction of truncated text and tables from final Markdown.
    \item \textbf{A comprehensive evaluation of current systems.} We benchmark 22 representative pipeline-based specialized VLMs, end-to-end specialized VLMs, and general VLMs under the same data and scoring protocol.
\end{itemize}

\section{Related Work}

\paragraph{Vision-language models.}
Vision-language models (VLMs) combine visual encoding with language generation, enabling models to respond to image--text inputs through multimodal instruction tuning~\citep{liu2023visualinstructiontuning}. With advances in visual recognition and structured generation, general-purpose VLMs can extract content from document images and organize it according to user instructions~\citep{kimiteam2026kimik3openfrontier,qwen38}. This provides a prompt-based interface for document parsing without additional task-specific fine-tuning, allowing the same model to perform different content extraction and organization tasks.

\paragraph{Document OCR models.}
Document OCR has evolved from text recognition toward the direct generation of structured document representations~\citep{kim2022ocr,blecher2024nougat}. Current specialized parsers primarily follow pipeline-based and end-to-end designs. Pipeline-based methods perform layout localization, region-level content recognition, and document assembly in stages, allowing different regions to be processed with appropriate recognition and post-processing procedures~\citep{niu2026mineru2,cui2025paddleocr}. End-to-end methods instead learn document perception and structured generation within a unified model, directly converting page images into parsed outputs~\citep{lu2026ovisocr2,dong2026qianfanocrunifiedendtoendmodel}. These differences in region localization, content generation, and output assembly motivate evaluation beyond recognition accuracy to assess how faithfully the final outputs preserve document information.

\begin{table}[!t]
\caption{Comparison of representative document parsing benchmarks by document-type coverage, supported evaluation targets, and evaluation paradigm.}
\label{tab:benchmark-position}
\centering
\footnotesize
\setlength{\tabcolsep}{3.2pt}
\papertablerows{1.12}
\resizebox{\textwidth}{!}{%
\begin{tabular}{lccccccccccc}
\toprule
\multicolumn{1}{c}{Benchmark} &
\multicolumn{1}{c}{Types} &
\multicolumn{8}{c}{Evaluation coverage} &
\multicolumn{2}{c}{Evaluation paradigm} \\
\cmidrule(lr){3-10}\cmidrule(lr){11-12}
 & & Layout & Text & Table & Formula & \shortstack{Reading\\order} & Figure & T-Text & T-Table & \shortstack{Single-\\task} & \shortstack{End-to-\\end} \\
\midrule
\multicolumn{12}{l}{\textit{Task-focused benchmarks}} \\
PubLayNet~\citep{zhong2019publaynet} & 1 & \checkmark & -- & -- & -- & -- & -- & -- & -- & \checkmark & -- \\
DocLayNet~\citep{pfitzmann2022doclaynet} & 6 & \checkmark & -- & -- & -- & -- & -- & -- & -- & \checkmark & -- \\
Robust Reading~\citep{karatzas2015icdar} & 1 & -- & \checkmark & -- & -- & -- & -- & -- & -- & \checkmark & -- \\
PubTabNet~\citep{zhong2020image} & 1 & -- & -- & \checkmark & -- & -- & -- & -- & -- & \checkmark & -- \\
SciTSR~\citep{chi2019complicated} & 1 & -- & -- & \checkmark & -- & -- & -- & -- & -- & \checkmark & -- \\
Im2LaTeX-100K~\citep{deng2017image} & 1 & -- & -- & -- & \checkmark & -- & -- & -- & -- & \checkmark & -- \\
UniMER-Test~\citep{wang2024unimernet} & 1 & -- & -- & -- & \checkmark & -- & -- & -- & -- & \checkmark & -- \\
ReadingBank~\citep{wang2021layoutreader} & 1 & -- & -- & -- & -- & \checkmark & -- & -- & -- & \checkmark & -- \\
HRDoc~\citep{10.1609/aaai.v37i2.25277} & 1 & -- & -- & -- & -- & -- & -- & -- & -- & \checkmark & -- \\
DocHieNet~\citep{xing2024dochienet} & 5 & -- & -- & -- & -- & -- & -- & -- & -- & \checkmark & -- \\
\midrule
\multicolumn{12}{l}{\textit{Page-level end-to-end benchmarks}} \\
Fox~\citep{liu2024focus} & 2 & -- & \checkmark & -- & -- & -- & -- & -- & -- & -- & \checkmark \\
Nougat~\citep{blecher2024nougat} & 1 & -- & \checkmark & \checkmark & \checkmark & -- & -- & -- & -- & -- & \checkmark \\
GOT OCR 2.0~\citep{wei2024general} & 2 & -- & \checkmark & \checkmark & \checkmark & -- & -- & -- & -- & -- & \checkmark \\
olmOCR-Bench~\citep{poznanski2025olmocr} & 7 & -- & \checkmark & \checkmark & \checkmark & \checkmark & -- & -- & -- & -- & \checkmark \\
OmniDocBench~\citep{ouyang2025omnidocbench} & 9 & \checkmark & \checkmark & \checkmark & \checkmark & \checkmark & -- & -- & -- & \checkmark & \checkmark \\
\midrule
\multicolumn{12}{l}{\textit{Document-level end-to-end benchmarks}} \\
READoc~\citep{li2025readoc} & 3 & -- & \checkmark & \checkmark & \checkmark & \checkmark & -- & -- & -- & -- & \checkmark \\
MPDocBench-Parse~\citep{zhou2026mpdocbench} & 15 & \checkmark & \checkmark & \checkmark & \checkmark & \checkmark & \checkmark & \checkmark & \checkmark & \checkmark & \checkmark \\
FinDocBench~\citep{qian2026lingdtvlocrstructureawaredocumentlevelparsing} & 6 & \checkmark & \checkmark & \checkmark & \checkmark & \checkmark & -- & -- & \checkmark & -- & \checkmark \\
\textbf{Dianjin-DocBench} & \textbf{16} & \checkmark & \checkmark & \checkmark & \checkmark & \checkmark & \checkmark & \checkmark & \checkmark & \checkmark & \checkmark \\
\bottomrule
\end{tabular}%
}
\end{table}

\paragraph{Document parsing benchmarks.}
Early document parsing benchmarks primarily assess individual capabilities, such as layout analysis, table recognition, and formula recognition~\citep{zhong2019publaynet,zhong2020image,wang2024unimernet}. While useful for evaluating specific components, these isolated tasks do not fully characterize the quality of complete document outputs. Subsequent benchmarks extend evaluation to full-page and document-level structured extraction, covering multiple content elements, reading order, and document structure~\citep{ouyang2025omnidocbench,li2025readoc}. Photographed-document and multilingual benchmarks broaden the input conditions considered in evaluation~\citep{du2025docptbench,li2026mdpbench}, while multi-page benchmarks explicitly assess content continuity and reconstruction across layout regions and page boundaries~\citep{zhou2026mpdocbench}. Financial-document benchmarks further bring domain-specific content and document-level parsing into focus~\citep{qian2026lingdtvlocrstructureawaredocumentlevelparsing}. Building on this progression, Dianjin-DocBench focuses on the combination of complex numerical tables, charts and seals, and within-page and cross-page content fragmentation in financial documents. It jointly evaluates page-level content recognition, visual preservation under different region granularities, and document-level reconstruction of truncated content.

\section{Dianjin-DocBench Dataset}
\label{sec:dataset}

The benchmark is organized around two complementary requirements: preserving the content visible on each financial document page and recovering the text and tables that form continuous units across layout or page boundaries. Both are annotated from the same source documents, so page-level recognition and document-level reconstruction can be evaluated against consistent ground truth.

\subsection{Document collection and coverage}

\begin{figure}[!t]
    \centering
    \includegraphics[width=0.95\linewidth]{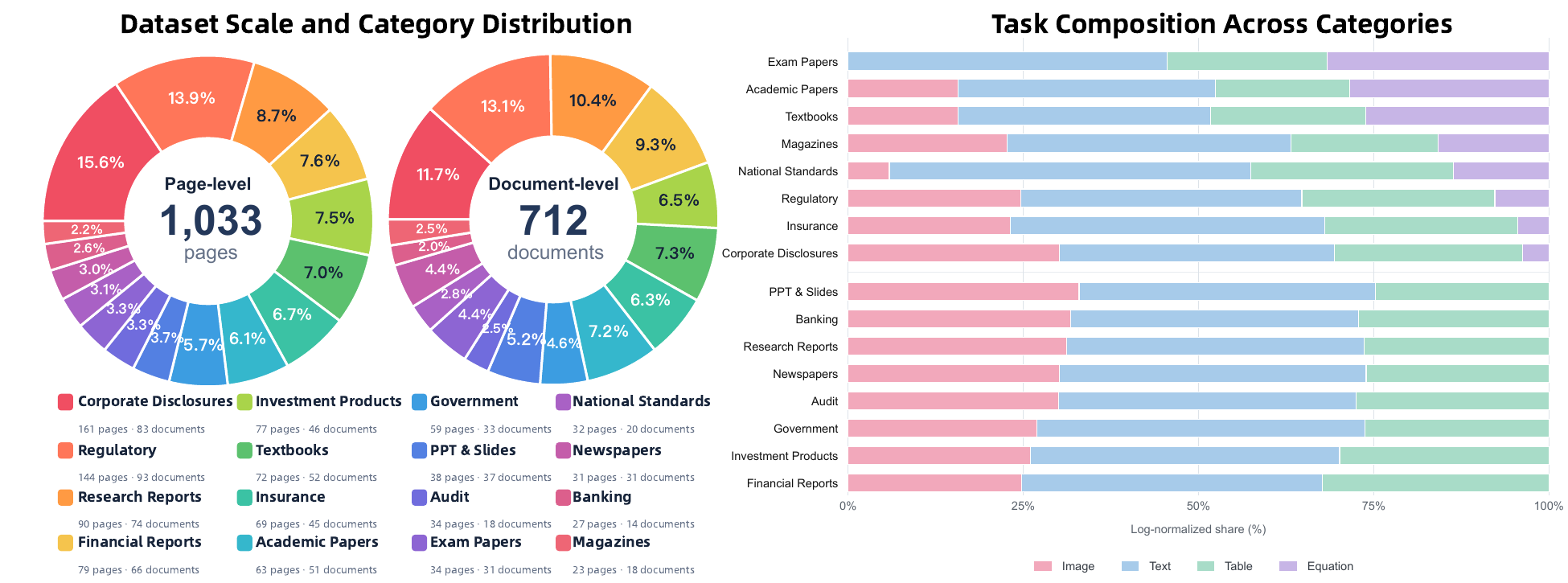}
    \caption{Dataset scale and category distribution (left), together with the relative composition of image, text, table, and equation regions across categories (right).}
    \label{fig:distribution}
\end{figure}

Dianjin-DocBench contains 712 documents and 1,033 pages spanning 16 financial and finance-related categories in Chinese and English. The collection includes corporate disclosures, regulatory documents, research reports, financial reports, investment products, textbooks, insurance documents, academic papers, government documents, PPT and slides, audit documents, exam papers, national standards, newspapers, banking documents, and magazines. As shown in Figure~\ref{fig:distribution}, the proportions of text, tables, formulas, and images vary across document categories, resulting in different parsing demands.

Financial content motivates evaluation beyond transcription. A correctly transcribed paragraph may still lose the chart or seal that accompanies it; a table may be locally accurate but incomplete when its continuation is left on the next page. We therefore provide page-level annotations with fragments kept separate and document-level annotations with fragments correctly joined, to evaluate content recognition and truncated-content linking. We also report evaluation results separately by document category and language.

\subsection{Three-stage manual annotation}
\label{sec:annotation}

\begin{figure}[!t]
    \centering
    \includegraphics[width=0.95\linewidth]{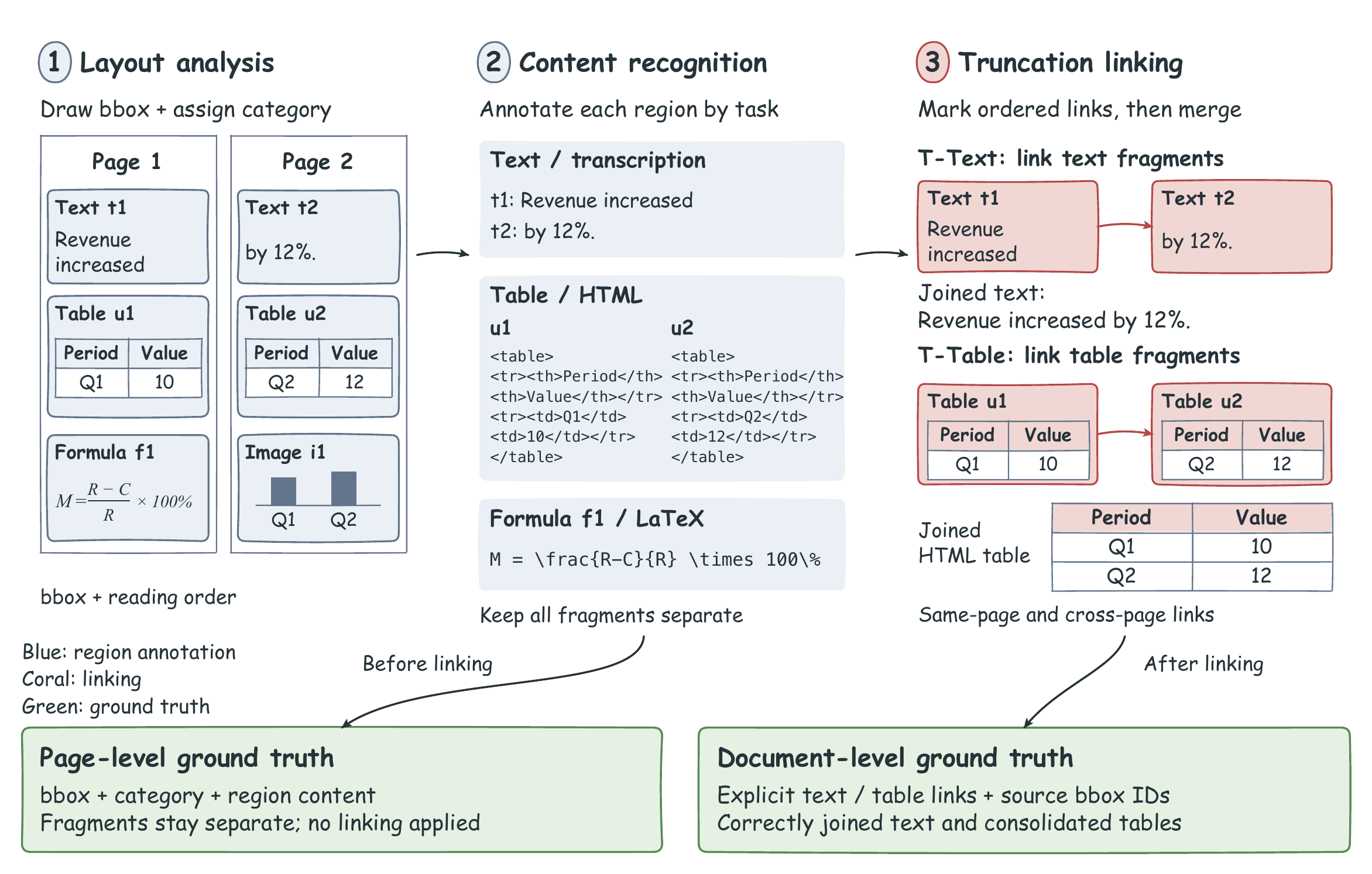}
    \caption{Three-stage manual annotation workflow. Region boxes and categories are first annotated, followed by task-specific text, table, and formula content. Continuation relations are then marked to construct correctly joined text and tables. Stage 2 supplies page-level annotations with fragments kept separate; Stage 3 supplies document-level annotations with explicit links and consolidated content.}
    \label{fig:annotation-workflow}
\end{figure}

The annotation process consists of layout analysis, content recognition, and truncated-content linking, with human annotation at each stage. The process produces both an unmerged page-level representation and a linked document-level representation.

\paragraph{Stage 1: Layout analysis.}
Bounding boxes are manually drawn on document pages and assigned semantic categories. The schema contains 15 region classes: text, title, table, image, header, footer, algorithm, side text, seal, visual caption, visual footnote, page number, reference text, equation, and page footnote. A region retains its box coordinates, allowing later content and relation annotations to refer to the same visual evidence. Reading-order annotations describe the sequence in which textual regions should be read.

\paragraph{Stage 2: Content recognition.}
The content within each box is manually annotated according to its task. Textual regions receive text transcriptions, tables receive structured HTML annotations, and formulas receive LaTeX annotations. The region categories connect these task-specific targets to the layout layer. Image and seal regions retain their spatial annotations for visual-region evaluation. Image annotations also cover images embedded within table cells, enabling evaluation of parsers' ability to identify and preserve such visual content in tables. At this stage, fragments remain separate even when they belong to one continuous paragraph or table. The resulting page-level ground truth records what appears on each page without applying truncation links or merging the fragments.

\paragraph{Stage 3: Truncated-content linking.}
Text and table boxes requiring continuation are manually inspected, and the relevant boxes and their connection order are annotated. Relations may connect separated regions within a page or extend across pages. Correctly joined text or consolidated table content is then constructed to form the linked document representation. A continuation label therefore identifies both the source fragments and the complete content they should form; it is not inferred solely from spatial adjacency. The page-level representation remains available alongside this document-level ground truth.

\subsection{Two annotation levels for two evaluation targets}

The page-level target preserves region boundaries and their original content. It supports text, table, and formula recognition, reading order, and visual localization. The document-level target additionally encodes the relations and consolidated content needed for truncated-text and truncated-table evaluation. A pair of fragments can consequently be recognized correctly at page level while still being joined incorrectly at document level.

For text, a continuation group is an ordered sequence of fragments; adjacent members define the required joining edges. For tables, the group identifies the component table regions and their consolidated HTML target. Same-page and cross-page relations are retained as separate evaluation scopes. This separation tests continuity without allowing strong transcription scores to stand in for successful joining.

\section{Evaluation Protocol}
\label{sec:evaluation}

\subsection{Visual-region metric design}
\label{sec:image-metric}

\begin{figure}[!t]
    \centering
    \includegraphics[width=0.95\linewidth]{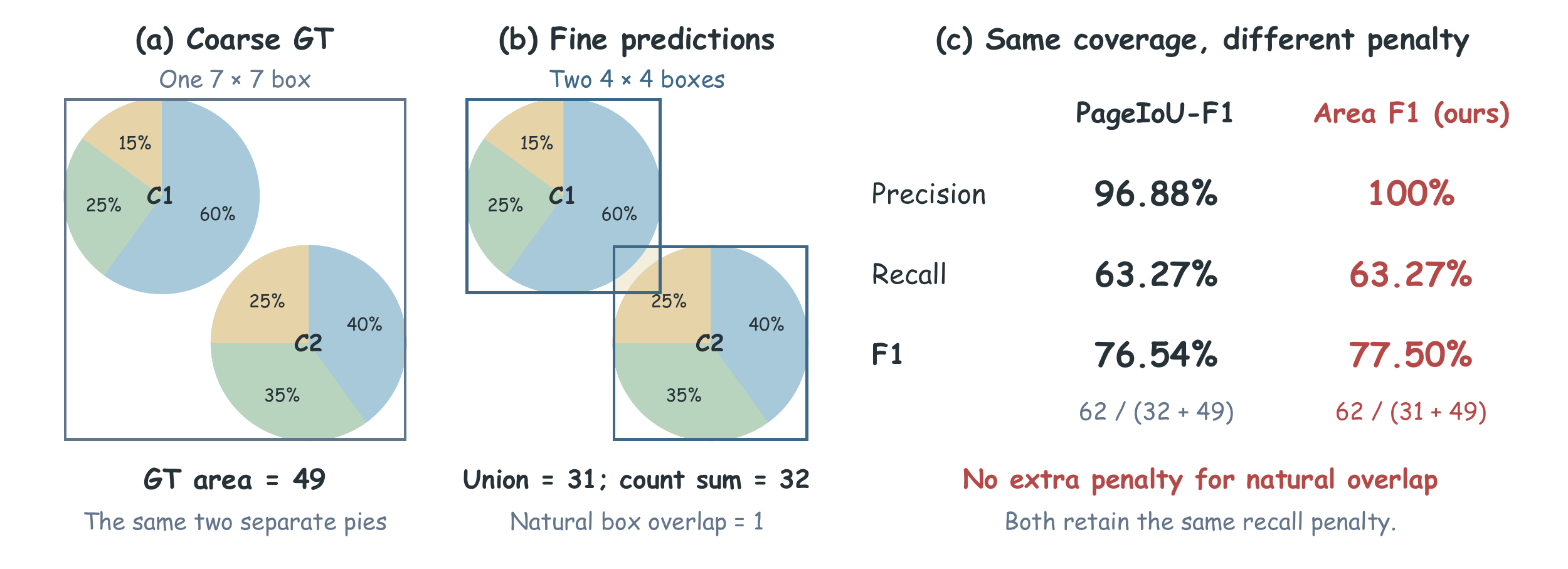}
    \caption{Natural overlap under different image-region granularities. Tight predicted boxes preserve both pie charts, but their overlap introduces an additional precision penalty under coverage counting. Area F1 avoids this penalty. The constructed comparison evaluates PageIoU-style count F1 and Area F1 over full bounding-box areas.}
    \label{fig:area-f1-overlap}
\end{figure}

Image evaluation measures whether a parser preserves the spatial extent of visual evidence in financial documents, including charts, other images, and seals. A key challenge is the difference in region granularity between predictions and annotations: the same multi-panel figure may be represented by one enclosing box or several boxes around individual subfigures. Evaluation should accommodate reasonable differences in this grouping while accounting for omitted regions and excess predicted area.

MinerU2.5 introduces PageIoU to address granularity differences through per-pixel coverage counts~\citep{niu2026mineru2}. However, counting overlapping coverage can introduce an additional penalty in the corresponding count-based F1, even though the overlap does not change the union of the predicted regions. Figure~\ref{fig:area-f1-overlap} illustrates this issue: the tight boxes of two separate pie charts naturally overlap, but this overlap does not indicate incorrect extraction. To avoid penalizing such valid decompositions solely for repeated coverage, we propose \textbf{Area F1}, which compares the unions of predicted and annotated visual regions rather than their coverage multiplicities.

For page $p$, let $G_p$ be the union of ground-truth image and seal boxes, and $P_p$ the union of predicted visual boxes. All boxes are expressed in a common page coordinate system, and areas are computed over the full rectangles. With $I_p=|G_p\cap P_p|$, area precision, recall, and F1 are
\begin{equation}
\operatorname{Precision}_p=\frac{I_p}{|P_p|},\qquad
\operatorname{Recall}_p=\frac{I_p}{|G_p|},\qquad
\operatorname{AreaF1}_p=\frac{2I_p}{|G_p|+|P_p|}.
\end{equation}

Unioning boxes counts each covered location only once, making Area F1 invariant to changes in box decomposition or overlapping coverage that leave the region unions unchanged. Precision penalizes predicted area outside the annotated union, while recall penalizes annotated area left uncovered. This removes the additional penalty for overlap without ignoring spatial discrepancies between coarse and fine boxes. When only one of $G_p$ and $P_p$ is empty, the score is zero; pages with both sets empty are excluded. Image F1 is the mean Area F1 over eligible pages. The metric evaluates visual localization and preservation, not interpretation of the information within a chart.

\subsection{Page-level recognition and reading order}

Predicted Markdown is separated into text, tables, and formulas and aligned with the corresponding page annotations. Text uses normalized edit distance (Edit), tables use tree-edit-distance-based similarity (TEDS)~\citep{zhong2020image} and its structure-only variant (TEDS-S), and formulas use character detection matching (CDM)~\citep{wang2024cdm}. Images are evaluated using Area F1, defined in Section~\ref{sec:image-metric}, to measure visual-region localization and preservation. Reading order is evaluated using edit distance on the aligned textual sequence. Lower Edit indicates fewer recognition or ordering errors; higher TEDS, TEDS-S, CDM, and Area F1 indicate better performance on their respective tasks.

Headers, footers, page numbers, and page footnotes are excluded from the main text and reading-order scores, following the treatment of inconsistently emitted peripheral content in page-level parsing evaluation. They remain annotated in the dataset.

The page-level Overall score equally weights text, formula, table, and image performance. With text Edit on a 0--1 scale and formula CDM, table TEDS, and Image F1 on a 0--100 scale,
\begin{equation}
\operatorname{Overall}=\frac{100(1-E_{\mathrm{text}})+C_{\mathrm{formula}}+T_{\mathrm{table}}+F_{\mathrm{image}}}{4}.
\end{equation}

Here $E_{\mathrm{text}}$, $C_{\mathrm{formula}}$, $T_{\mathrm{table}}$, and $F_{\mathrm{image}}$ denote text Edit, formula CDM, table TEDS, and Image F1, respectively. Systems without usable visual localization receive zero image credit. Reading order and truncated-content reconstruction are reported separately and excluded from Overall.

\subsection{Truncated-content reconstruction}
\label{sec:continuation}
\label{sec:ttext}
\label{sec:ttable}

We evaluate truncated text (T-Text) and tables (T-Table) in the final document Markdown against the linked document-level annotations, reporting same-page and cross-page results separately. The evaluator aligns and scores the output without adding missing links or merging fragments.

For T-Text, annotated fragments are located through recognition-tolerant matching. A link is recovered only when adjacent fragments appear in order within one reconstructed text block. We report edge precision, recall, and F1; group recall requires all links in a group to be recovered. Edit measures reconstructed text fidelity separately.

For T-Table, predicted tables are aligned with the consolidated HTML targets. TEDS, TEDS-S, and Edit assess content and structure and are averaged over annotated continuation groups. F1 evaluates recovery of links between table fragments and is aggregated at document level, distinguishing content similarity from successful joining.

\section{Experiments and Analysis}
\label{sec:experiments}

We organize the evaluated systems into pipeline-based specialized VLMs, end-to-end specialized VLMs, and general VLMs. Pipeline systems expose native layout, recognition, and assembly outputs; end-to-end parsers produce structured content directly; general VLMs are evaluated through page-level calls and ordered multi-image document calls. For truncated-content experiments, we compare only models that support the corresponding tasks.

\subsection{Page-level completeness and visual evidence}

% Declare the page-level results early so the float can use the preceding page bottom.
\begin{table}[!t]
\caption{Unified page-level results on Dianjin-DocBench, grouped by inference design and ordered by Overall within each group. Overall equally weights text, formula, table, and figure scores; N/A layout contributes zero. Overall, CDM, Area F1, TEDS, and TEDS-S are reported on a 0--100 scale; Edit remains on a 0--1 scale. Lower is better for Edit metrics; higher is better otherwise.}
\label{tab:main-results}
\centering
\footnotesize
\setlength{\tabcolsep}{1.3pt}
\papertablerows{1.04}
\setlength{\aboverulesep}{0.6pt}
\setlength{\belowrulesep}{0.7pt}
\begin{tabular*}{\textwidth}{@{\extracolsep{\fill}}lrrrrrrr@{}}
\toprule
Model & \multicolumn{1}{c}{Overall} & \multicolumn{1}{c}{Text} & \multicolumn{1}{c}{Formula} & \multicolumn{1}{c}{Figure} & \multicolumn{2}{c}{Table} & \multicolumn{1}{c}{\shortstack{Reading\\order}} \\
\cmidrule(lr){2-2}\cmidrule(lr){3-3}\cmidrule(lr){4-4}\cmidrule(lr){5-5}\cmidrule(lr){6-7}\cmidrule(lr){8-8}
 & $\uparrow$ & Edit$\downarrow$ & CDM$\uparrow$ & Area F1$\uparrow$ & TEDS$\uparrow$ & TEDS-S$\uparrow$ & Edit$\downarrow$ \\
\midrule
\multicolumn{8}{l}{\textit{Pipeline-based Specialized VLMs}} \\
\midrule
TeleOCR~\citep{teleocr} & \textbf{90.29} & 0.0430 & 93.32 & \textbf{83.56} & 88.57 & 90.14 & 0.3116 \\
MinerU2.5-Pro~\citep{wang2026mineru2} & 89.68 & 0.0430 & 96.03 & 75.69 & \textbf{91.30} & \textbf{92.65} & 0.3102 \\
PaddleOCR-VL-1.6~\citep{zhang2026paddleocr} & 88.68 & 0.0630 & 94.85 & 79.51 & 86.65 & 88.63 & 0.3311 \\
PaddleOCR-VL-1.5~\citep{cui2026paddleocr} & 88.29 & 0.0623 & 94.21 & 79.51 & 85.69 & 87.69 & 0.3309 \\
GLM-OCR~\citep{duan2026glmocrtechnicalreport} & 87.27 & 0.0903 & 92.81 & 78.91 & 86.38 & 88.32 & 0.3571 \\
PaddleOCR-VL~\citep{cui2025paddleocr} & 87.22 & 0.0595 & 95.08 & 74.44 & 85.33 & 87.20 & 0.3326 \\
MinerU2.5~\citep{niu2026mineru2} & 87.07 & 0.0425 & 96.12 & 69.24 & 87.15 & 88.73 & 0.3129 \\
Youtu-Parsing~\citep{cao2026youtuparsingperceptionstructuringrecognition} & 84.47 & 0.0282 & 89.48 & 61.86 & 89.35 & 91.34 & 0.3091 \\
MonkeyOCR-Pro-3B~\citep{li2025monkeyocrdocumentparsingstructurerecognitionrelation} & 79.73 & 0.0762 & 86.35 & 60.98 & 79.20 & 82.18 & 0.3590 \\
Dolphin-v2~\citep{feng2026dolphinv2universaldocumentparsing} & 78.23 & 0.0674 & 86.99 & 46.81 & 85.87 & 87.69 & 0.3324 \\
\midrule
\multicolumn{8}{l}{\textit{End-to-End Specialized VLMs}} \\
\midrule
OvisOCR2~\citep{lu2026ovisocr2} & 86.94 & \textbf{0.0218} & 94.35 & 65.84 & 89.76 & 90.99 & \textbf{0.2919} \\
dots.mocr~\citep{zheng2026multimodalocrparsedocuments} & 85.42 & 0.0675 & 89.34 & 70.50 & 88.59 & 90.42 & 0.3368 \\
\href{https://huggingface.co/Logics-MLLM/Logics-Parsing-v2}{Logics-Parsing-v2}~\citep{chen2025logicsparsingtechnicalreport} & 83.04 & 0.0382 & 95.55 & 51.88 & 88.56 & 90.49 & 0.3107 \\
Qianfan-OCR~\citep{dong2026qianfanocrunifiedendtoendmodel} & 81.65 & 0.0837 & 93.02 & 57.39 & 84.58 & 86.95 & 0.3320 \\
FireRed-OCR~\citep{wu2026fireredocrtechnicalreport} & 69.13 & 0.0469 & \textbf{96.27} & N/A & 84.96 & 86.85 & 0.3145 \\
DeepSeek-OCR-2~\citep{wei2026deepseekocr2visualcausal} & 67.68 & 0.0497 & 93.70 & N/A & 81.99 & 84.72 & 0.3256 \\
HunyuanOCR-1.5~\citep{HunyuanOCR_1_5_2026} & 66.51 & 0.0584 & 91.54 & N/A & 80.33 & 82.70 & 0.3331 \\
\midrule
\multicolumn{8}{l}{\textit{General VLMs}} \\
\midrule
% Kimi-K2.6 & 78.71 & 0.0578 & 93.26 & 40.18 & 87.17 & 89.33 & 0.3282 \\
% Kimi K3 & 77.67 & 0.0558 & 95.29 & 31.88 & 89.10 & 91.19 & 0.3238 \\
% Qwen3.5-Plus & 76.60 & 0.0559 & 92.70 & 37.14 & 82.15 & 84.95 & 0.3351 \\
% Qwen3.8-Max & 74.62 & 0.0430 & 95.46 & 17.81 & 89.50 & 90.97 & 0.3150 \\
% Ovis2.6-30B-A3B & 69.90 & 0.0346 & 96.17 & N/A & 86.90 & 88.77 & 0.3049 \\
Kimi-K3~\citep{kimiteam2026kimik3openfrontier} & 85.99 & 0.0560 & 95.05 & 66.73 & 87.77 & 89.81 & 0.3243 \\
Kimi-K2.6 & 84.79 & 0.0547 & 93.49 & 63.26 & 87.87 & 89.81 & 0.3330 \\
Qwen3.5-Plus~\citep{qwen3.5} & 80.34 & 0.0821 & 90.91 & 59.02 & 79.62 & 82.37 & 0.3495 \\
Ovis2.6-30B-A3B~\citep{lu2025ovis25technicalreport} & 74.65 & 0.0413 & 95.24 & 17.69 & 89.78 & 91.46 & 0.3089 \\
Qwen3.8-Max~\citep{qwen38} & 73.35 & 0.0979 & 94.46 & 23.51 & 85.22 & 86.89 & 0.3223 \\
\bottomrule
\end{tabular*}
\end{table}

As shown in Table~\ref{tab:main-results}, pipeline-based systems lead overall page-level performance, while end-to-end specialized models achieve the best results on text, formula, and reading-order tasks. Strong recognition performance is therefore not restricted to a single inference design. General VLMs are also competitive on formula and table recognition, but their image-preservation results vary much more widely. The main distinction between these approaches lies not in whether they can recognize document content, but in how consistently they handle its different forms.

\paragraph{Pipeline systems preserve visual evidence well.}
The leading pipeline systems retain image regions more effectively than both end-to-end specialized models and general VLMs. Their explicit layout-detection and region-extraction stages provide a dedicated path for preserving visual content, which may help explain this advantage. Nevertheless, substantial variation within the pipeline group shows that adopting a staged design alone is insufficient. Reliable image preservation remains an important area for improvement across parsing approaches.

\subsection{Same-page continuity}

\paragraph{Truncated text.}
As shown in Table~\ref{tab:within-page-ttext}, end-to-end specialized models are effective at recovering same-page text continuity, outperforming the compared pipeline systems on connection recovery. They generate continuous text directly without an additional joining tool, suggesting that page context provides useful cues for joining separated fragments. General VLMs can also perform strongly in this setting. However, recall remains lower than precision, and complete groups are still missed. The remaining difficulty is therefore not simply recognizing individual fragments, but recovering all of the connections needed to reconstruct a passage.

\paragraph{Truncated tables.}
As shown in Table~\ref{tab:within-page-ttable}, same-page table joining remains largely unresolved. Since current specialized OCR models do not support this task, we evaluate only general VLMs. Even the strongest model, Kimi-K3, achieves an F1 of only 12.92. Partial recovery of table content and structure is much more successful than recovery of the connections between fragments. Unlike continuous prose, these fragments must be integrated into a shared row-and-column structure. The results suggest that this structural reconstruction remains a major obstacle beyond recognizing the individual fragments.

\begin{table}[!t]
\caption{Same-page T-Text results. P, R, and F1 measure the recovery of links between text fragments; Group R measures the recall of completely connected groups. Edit evaluates the reconstructed text.}
\label{tab:within-page-ttext}
\centering\footnotesize
\setlength{\tabcolsep}{4pt}\papertablerows{1.03}
\begin{tabular*}{\textwidth}{@{\extracolsep{\fill}}lrrrrr@{}}
\toprule
Model & Edit$\downarrow$ & P$\uparrow$ & R$\uparrow$ & F1$\uparrow$ & Group R$\uparrow$ \\
\midrule
\multicolumn{6}{l}{\textit{Pipeline-based Specialized VLMs}} \\
\midrule
MinerU2.5-Pro & 0.2209 & 80.00 & 32.62 & 46.34 & 34.25 \\
PaddleOCR-VL-1.6 & 0.1448 & 90.71 & 54.51 & 68.10 & 55.71 \\
PaddleOCR-VL-1.5 & 0.1356 & 90.85 & 55.36 & 68.80 & 56.62 \\
\midrule
\multicolumn{6}{l}{\textit{End-to-End Specialized VLMs}} \\
\midrule
OvisOCR2 & 0.1205 & \textbf{96.67} & 62.23 & 75.72 & 63.47 \\
FireRed-OCR & 0.1207 & 95.21 & 59.66 & 73.35 & 60.73 \\
DeepSeek-OCR-2 & 0.2419 & 85.54 & 60.94 & 71.18 & 62.56 \\
HunyuanOCR-1.5 & 0.1727 & 88.77 & 71.24 & 79.05 & 73.52 \\
\midrule
\multicolumn{6}{l}{\textit{General VLMs}} \\
\midrule
Kimi-K3 & \textbf{0.0910} & 90.21 & 75.11 & \textbf{81.97} & 76.71 \\
Kimi-K2.6 & 0.1331 & 89.67 & 70.82 & 79.14 & 73.52 \\
Ovis2.6-30B-A3B & 0.1912 & 93.63 & 63.09 & 75.38 & 63.93 \\
Qwen3.8-Max & 0.2039 & 82.52 & 36.48 & 50.60 & 36.53 \\
Qwen3.5-Plus & 0.1288 & 80.45 & \textbf{75.97} & 78.15 & \textbf{77.63} \\
\bottomrule
\end{tabular*}
\end{table}

\begin{table}[!t]
\caption{Same-page T-Table results. F1 measures the recovery of links between table fragments; TEDS, TEDS-S, and Edit evaluate the reconstructed tables.}
\label{tab:within-page-ttable}
\centering\footnotesize
\setlength{\tabcolsep}{4pt}\papertablerows{1.03}
\begin{tabular*}{\textwidth}{@{\extracolsep{\fill}}lrrrr@{}}
\toprule
Model & TEDS$\uparrow$ & TEDS-S$\uparrow$ & Edit$\downarrow$ & F1$\uparrow$ \\
\midrule
\multicolumn{5}{l}{\textit{General VLMs}} \\
\midrule
Kimi-K3 & \textbf{67.32} & \textbf{72.83} & \textbf{0.2984} & \textbf{12.92} \\
Kimi-K2.6 & 42.47 & 60.28 & 0.4438 & 2.94 \\
Ovis2.6-30B-A3B & 48.33 & 53.48 & 0.5021 & 0.00 \\
Qwen3.8-Max & 55.59 & 65.51 & 0.3885 & 2.94 \\
Qwen3.5-Plus & 45.78 & 64.55 & 0.4468 & 3.57 \\
\bottomrule
\end{tabular*}
\end{table}

\subsection{Cross-page continuity}

\paragraph{Truncated text.}
As shown in Table~\ref{tab:cross-page-ttext}, general VLMs can recover cross-page text connections from ordered page images, but performance is uneven. Precision remains relatively high across models, whereas recall varies substantially. This pattern indicates that the models often make valid connections when they attempt to join fragments, yet leave many true continuations unresolved. Missed connections are thus a persistent limitation: providing adjacent pages makes cross-page recovery possible, but does not ensure that the available context is used completely.

\paragraph{Truncated tables.}
As shown in Table~\ref{tab:cross-page-ttable}, cross-page table joining is better supported than same-page joining. Pipeline systems with native table-consolidation stages recover connections effectively, showing that explicit assembly remains a useful approach to document-level reconstruction. General VLMs can achieve similarly strong or better results, but their performance varies substantially. Notably, the same general models perform much worse on same-page table connections. Thus, cross-page success should not be interpreted as a general ability to reconnect tables fragmented by different layouts.

\begin{table}[!t]
\centering
\begin{minipage}{\textwidth}
\caption{Cross-page T-Text results. P, R, and F1 measure the recovery of links between text fragments; Group R measures the recall of completely connected groups. Edit evaluates the reconstructed text.}
\label{tab:cross-page-ttext}
\centering\footnotesize
\setlength{\tabcolsep}{4pt}\papertablerows{1.03}
\begin{tabular*}{\textwidth}{@{\extracolsep{\fill}}lrrrrr@{}}
\toprule
Model & Edit$\downarrow$ & P$\uparrow$ & R$\uparrow$ & F1$\uparrow$ & Group R$\uparrow$ \\
\midrule
\multicolumn{6}{l}{\textit{General VLMs}} \\
\midrule
Kimi-K2.6 & \textbf{0.1233} & 92.86 & 61.90 & 74.29 & 61.90 \\
Kimi K3 & 0.1563 & 96.36 & 63.10 & 76.26 & 63.10 \\
Qwen3.5-Plus & 0.1648 & 95.59 & \textbf{77.38} & \textbf{85.53} & \textbf{77.38} \\
Qwen3.8-Max & 0.3046 & 85.71 & 14.29 & 24.49 & 14.29 \\
Ovis2.6-30B-A3B & 0.2287 & \textbf{96.77} & 35.71 & 52.17 & 35.71 \\
\bottomrule
\end{tabular*}
\end{minipage}
\end{table}

\begin{table}[!t]
\centering
\begin{minipage}{\textwidth}
\caption{Cross-page T-Table results. F1 measures the recovery of links between table fragments; TEDS, TEDS-S, and Edit evaluate the reconstructed tables.}
\label{tab:cross-page-ttable}
\centering\footnotesize
\setlength{\tabcolsep}{4pt}\papertablerows{1.03}
\begin{tabular*}{\textwidth}{@{\extracolsep{\fill}}lrrrr@{}}
\toprule
Model & TEDS$\uparrow$ & TEDS-S$\uparrow$ & Edit$\downarrow$ & F1$\uparrow$ \\
\midrule
\multicolumn{5}{l}{\textit{Pipeline-based Specialized VLMs}} \\
\midrule
MinerU2.5-Pro & 86.69 & 88.73 & 0.1306 & 74.24 \\
PaddleOCR-VL-1.6 & 77.32 & 80.59 & 0.2073 & 69.00 \\
PaddleOCR-VL-1.5 & 77.50 & 80.87 & 0.2042 & 68.01 \\
PaddleOCR-VL & 75.29 & 78.35 & 0.2144 & 60.07 \\
MinerU2.5 & 82.41 & 84.93 & 0.1421 & 75.90 \\
\midrule
\multicolumn{5}{l}{\textit{General VLMs}} \\
\midrule
Kimi-K2.6 & 81.02 & 83.02 & 0.1833 & 73.93 \\
Kimi K3 & \textbf{87.64} & \textbf{89.61} & \textbf{0.1147} & \textbf{83.64} \\
Qwen3.5-Plus & 69.47 & 75.12 & 0.2636 & 51.04 \\
Qwen3.8-Max & 71.99 & 74.94 & 0.2615 & 43.25 \\
Ovis2.6-30B-A3B & 64.48 & 66.71 & 0.3398 & 17.75 \\
\bottomrule
\end{tabular*}
\end{minipage}
\end{table}

\subsection{Language and document-category variation}

As shown in Table~\ref{tab:language-results}, similar overall performance across languages can conceal task-specific differences. The leading pipeline systems perform strongly on both English and Chinese subsets, but individual models may remain consistent on text while differing considerably on images or tables. Moreover, the direction of these differences is not uniform across tasks. Cross-language robustness is therefore content-dependent, and an aggregate language score alone can obscure weaknesses in particular types of document content.

As shown in Table~\ref{tab:category-results}, parsing performance also depends strongly on document category. Many specialized systems perform well on financial reports and academic papers, yet struggle with insurance documents. These changes in relative performance show that no inference design dominates every category. Broad coverage of financial document types remains challenging even for systems with strong aggregate results.

\begin{table}[!t]
\caption{Page-level results on the English and Chinese subsets of Dianjin-DocBench.}
\label{tab:language-results}
\centering\scriptsize
\setlength{\tabcolsep}{2.4pt}\papertablerows{1.02}
\begin{tabular*}{\textwidth}{@{\extracolsep{\fill}}lrrrrrrrrrr@{}}
\toprule
Model & \multicolumn{2}{c}{Text Edit$\downarrow$} & \multicolumn{2}{c}{Formula CDM$\uparrow$} & \multicolumn{2}{c}{Image F1$\uparrow$} & \multicolumn{2}{c}{Table TEDS$\uparrow$} & \multicolumn{2}{c}{Overall$\uparrow$} \\
\cmidrule(lr){2-3}\cmidrule(lr){4-5}\cmidrule(lr){6-7}\cmidrule(lr){8-9}\cmidrule(lr){10-11}
 & EN & ZH & EN & ZH & EN & ZH & EN & ZH & EN & ZH \\
\midrule
\multicolumn{11}{l}{\textit{Pipeline-based Specialized VLMs}} \\
\midrule
TeleOCR & 0.0369 & 0.0468 & 95.28 & 91.46 & \textbf{85.24} & \textbf{82.14} & 83.19 & 91.94 & 90.00 & \textbf{90.22} \\
MinerU2.5-Pro & 0.0250 & 0.0540 & 96.09 & 95.97 & 78.34 & 73.51 & \textbf{88.28} & 93.19 & \textbf{90.05} & 89.32 \\
PaddleOCR-VL-1.6 & 0.0639 & 0.0625 & 94.47 & 95.20 & 79.25 & 79.73 & 80.17 & 90.70 & 86.87 & 89.85 \\
PaddleOCR-VL-1.5 & 0.0634 & 0.0617 & 95.66 & 92.82 & 79.25 & 79.73 & 78.34 & 90.28 & 86.73 & 89.17 \\
GLM-OCR & 0.0992 & 0.0849 & 95.05 & 90.69 & 78.35 & 79.38 & 79.36 & 90.77 & 85.71 & 88.09 \\
PaddleOCR-VL & 0.0475 & 0.0668 & 97.04 & 93.21 & 76.80 & 72.53 & 78.56 & 89.57 & 86.91 & 87.16 \\
MinerU2.5 & 0.0308 & 0.0496 & 97.09 & 95.20 & 73.31 & 65.86 & 81.18 & 90.88 & 87.12 & 86.75 \\
Youtu-Parsing & 0.0385 & 0.0220 & 92.10 & 86.97 & 69.89 & 55.40 & 84.42 & 92.43 & 85.64 & 83.15 \\
MonkeyOCR-Pro-3B & 0.0849 & 0.0709 & 86.21 & 86.48 & 66.11 & 56.67 & 71.82 & 83.82 & 78.91 & 79.97 \\
Dolphin-v2 & 0.0692 & 0.0663 & 87.91 & 86.10 & 52.30 & 42.62 & 78.48 & 90.48 & 77.94 & 78.15 \\
\midrule
\multicolumn{11}{l}{\textit{End-to-End Specialized VLMs}} \\
\midrule
OvisOCR2 & \textbf{0.0244} & \textbf{0.0203} & 93.00 & 95.63 & 74.92 & 58.35 & 83.91 & \textbf{93.43} & 87.35 & 86.34 \\
dots.mocr & 0.0722 & 0.0647 & 93.60 & 85.30 & 72.65 & 68.84 & 83.37 & 91.86 & 85.60 & 84.88 \\
Logics-Parsing-v2 & 0.0410 & 0.0365 & 94.71 & \textbf{96.35} & 54.63 & 49.49 & 84.60 & 91.04 & 82.46 & 83.31 \\
Qianfan-OCR & 0.0938 & 0.0776 & 91.59 & 94.38 & 68.41 & 48.26 & 76.77 & 89.46 & 81.85 & 81.09 \\
FireRed-OCR & 0.0433 & 0.0492 & 98.35 & 94.30 & 0.00 & 0.00 & 77.91 & 89.36 & 67.98 & 69.69 \\
DeepSeek-OCR-2 & 0.0605 & 0.0432 & 98.44 & 89.20 & 0.00 & 0.00 & 72.78 & 87.75 & 66.29 & 68.16 \\
HunyuanOCR-1.5 & 0.0703 & 0.0512 & 93.44 & 89.73 & 0.00 & 0.00 & 72.56 & 85.19 & 64.74 & 67.45 \\
\midrule
\multicolumn{11}{l}{\textit{General VLMs}} \\
\midrule
Kimi-K2.6 & 0.0774 & 0.0408 & 95.21 & 91.86 & 61.52 & 64.71 & 83.85 & 90.39 & 83.21 & 85.72 \\
Kimi K3 & 0.0649 & 0.0506 & 98.00 & 92.24 & 65.31 & 67.90 & 83.21 & 90.61 & 85.01 & 86.43 \\
Qwen3.5-Plus & 0.0678 & 0.0908 & 94.40 & 87.59 & 62.22 & 56.34 & 79.67 & 79.59 & 82.38 & 78.61 \\
Qwen3.8-Max & 0.0667 & 0.1169 & 94.79 & 94.14 & 22.44 & 24.38 & 83.61 & 86.22 & 73.54 & 73.26 \\
Ovis2.6-30B-A3B & 0.0332 & 0.0462 & \textbf{98.75} & 91.91 & 25.81 & 11.68 & 86.52 & 91.83 & 76.94 & 72.70 \\
\bottomrule
\end{tabular*}
\end{table}

\begin{table}[!t]
\caption{Performance across the 16 document categories in Dianjin-DocBench.}
\label{tab:category-results}
\centering\scriptsize
\setlength{\tabcolsep}{1.7pt}\papertablerows{1.00}
\resizebox{\textwidth}{!}{%
\begin{tabular}{lrrrrrrrrrrrrrrrr}
\toprule
Model & CD & REG & RR & FR & IP & TB & INS & AP & GOV & PPT & AUD & EXM & STD & NEWS & BANK & MAG \\
\midrule
\multicolumn{17}{l}{\textit{Pipeline-based Specialized VLMs}} \\
\midrule
TeleOCR & 71.24 & \textbf{92.55} & 90.32 & \textbf{95.27} & \textbf{92.49} & \textbf{93.57} & 61.09 & 95.90 & 87.44 & 80.10 & \textbf{91.09} & 93.94 & 86.29 & 75.85 & 82.43 & 92.90 \\
MinerU2.5-Pro & 70.60 & 91.52 & 86.25 & 93.19 & 90.43 & 91.04 & 54.75 & \textbf{96.81} & 90.71 & 87.64 & 82.01 & \textbf{94.50} & 95.30 & \textbf{77.35} & \textbf{85.03} & 96.79 \\
PaddleOCR-VL-1.6 & 77.63 & 89.20 & 91.15 & 94.00 & 87.09 & 85.33 & 63.56 & 95.76 & 88.01 & 71.71 & 89.24 & 93.18 & 92.80 & \textbf{77.35} & 82.75 & 89.12 \\
PaddleOCR-VL-1.5 & 77.70 & 88.93 & \textbf{91.41} & 92.92 & 86.38 & 84.82 & 55.71 & 96.64 & 87.33 & 71.08 & 89.67 & 93.80 & 92.71 & 76.96 & 81.32 & 84.79 \\
GLM-OCR & 76.87 & 86.50 & 89.87 & 92.58 & 84.74 & 87.56 & 63.46 & 96.56 & 86.42 & 69.21 & 84.65 & 90.66 & 90.80 & 72.61 & 78.16 & 79.66 \\
PaddleOCR-VL & 87.46 & 85.09 & 89.75 & 88.70 & 87.83 & 84.58 & 53.08 & 95.79 & 87.09 & 79.19 & 81.29 & 87.64 & \textbf{96.25} & 75.66 & 71.31 & 91.05 \\
MinerU2.5 & 64.50 & 88.05 & 84.28 & 91.98 & 91.57 & 92.39 & 62.72 & 95.13 & 86.88 & 75.43 & 70.77 & 90.66 & 91.32 & 73.03 & 76.86 & \textbf{96.89} \\
Youtu-Parsing & 83.31 & 87.70 & 82.96 & 92.71 & 85.91 & 86.56 & \textbf{81.17} & 93.40 & 88.12 & 82.25 & 73.32 & 90.52 & 75.13 & 70.37 & 67.06 & 87.58 \\
MonkeyOCR-Pro-3B & 59.84 & 83.52 & 78.81 & 81.18 & 81.11 & 83.86 & 51.73 & 91.32 & 79.29 & 66.98 & 64.13 & 81.98 & 91.24 & 67.64 & 58.96 & 75.04 \\
Dolphin-v2 & 60.72 & 77.39 & 75.06 & 81.34 & 80.12 & 82.81 & 76.95 & 89.66 & 76.45 & 66.32 & 63.86 & 87.11 & 62.45 & 64.65 & 69.64 & 85.36 \\
\midrule
\multicolumn{17}{l}{\textit{End-to-End Specialized VLMs}} \\
\midrule
OvisOCR2 & 64.12 & 87.64 & 87.87 & 93.83 & 87.45 & 85.39 & 60.31 & 96.33 & 75.37 & \textbf{87.89} & 83.86 & 90.69 & 84.29 & 74.40 & 77.13 & 89.89 \\
dots.mocr & 86.40 & 89.02 & 82.97 & 87.93 & 89.99 & 88.19 & 54.16 & 94.32 & 83.93 & 80.11 & 82.11 & 91.19 & 69.64 & 66.15 & 83.48 & 88.87 \\
Logics-Parsing-v2 & 65.12 & 86.03 & 84.35 & 88.24 & 85.54 & 78.27 & 66.66 & 75.36 & 83.69 & 81.24 & 68.72 & 92.40 & 76.35 & 74.08 & 71.42 & 88.83 \\
Qianfan-OCR & 61.55 & 86.86 & 81.37 & 91.03 & 85.00 & 89.29 & 61.71 & 93.68 & 75.11 & 71.50 & 61.01 & 86.87 & 93.41 & 20.90 & 61.02 & 89.48 \\
FireRed-OCR & 71.84 & 70.81 & 60.07 & 63.68 & 62.02 & 69.59 & 42.85 & 71.80 & 61.61 & 50.95 & 57.19 & 94.46 & 70.45 & 34.33 & 52.17 & 69.47 \\
DeepSeek-OCR-2 & 71.80 & 70.01 & 59.55 & 62.72 & 61.84 & 67.37 & 42.72 & 70.53 & 59.45 & 48.46 & 57.32 & 88.89 & 62.10 & 29.96 & 54.29 & 65.17 \\
HunyuanOCR-1.5 & 51.49 & 69.00 & 57.91 & 60.67 & 61.06 & 64.26 & 42.06 & 71.13 & 56.88 & 47.96 & 56.34 & 87.46 & 69.17 & 36.35 & 54.94 & 62.39 \\
\midrule
\multicolumn{17}{l}{\textit{General VLMs}} \\
\midrule
Kimi-K2.6 & 86.38 & 80.75 & 80.56 & 88.98 & 86.56 & 90.05 & 50.74 & 92.27 & 89.42 & 72.78 & 82.50 & 93.61 & 84.33 & 68.62 & 75.87 & 78.51 \\
Kimi K3 & \textbf{87.53} & 85.03 & 86.92 & 91.41 & 85.91 & 89.40 & 50.49 & 94.86 & \textbf{90.81} & 77.50 & 78.60 & 92.83 & 77.11 & 62.57 & 84.69 & 82.57 \\
Qwen3.5-Plus & 82.27 & 82.27 & 78.93 & 76.65 & 80.32 & 83.37 & 57.95 & 85.90 & 83.85 & 77.53 & 76.16 & 88.54 & 77.38 & 63.95 & 58.60 & 76.51 \\
Qwen3.8-Max & 75.22 & 74.17 & 62.71 & 67.21 & 62.14 & 74.68 & 48.25 & 83.51 & 63.10 & 69.62 & 67.46 & 90.98 & 85.66 & 48.32 & 57.30 & 70.23 \\
Ovis2.6-30B-A3B & 76.80 & 80.05 & 67.71 & 66.53 & 69.97 & 71.92 & 49.64 & 86.91 & 64.36 & 66.52 & 65.72 & 90.13 & 68.06 & 42.71 & 60.76 & 75.84 \\
\bottomrule
\end{tabular}}
\end{table}

\section{Conclusion}

Dianjin-DocBench addresses the need for document parsing evaluation that reflects the requirements of the financial domain. In financial documents, preserving numerical relationships, visual evidence, and content continuity is essential to retaining the meaning of the source material. By making these requirements explicit in its data and evaluation design, the benchmark reveals omissions and reconstruction failures that accurate transcription alone can conceal. Its finance-focused coverage and fine-grained evaluation support more informative comparisons and targeted improvements for financial document OCR. We hope Dianjin-DocBench will help advance document parsing toward more faithful financial information extraction and provide a foundation for research on reliable document understanding in this domain.

\subsection*{AI use statement}
We used LLM tools to assist with language polishing and translation. The authors reviewed the AI-assisted work and take responsibility for the final manuscript. Generative AI was not used to generate or alter the reported experimental results.

\bibliography{iclr2027_coference}
\bibliographystyle{iclr2027_conference}

\end{document}